\pdfoutput=1
\documentclass[10pt,twocolumn,letterpaper]{article}
\usepackage[pagenumbers]{cvpr}
\definecolor{cvprblue}{rgb}{0.21,0.49,0.74}
\usepackage[pagebackref,breaklinks,colorlinks,allcolors=cvprblue,hypertexnames=false]{hyperref}

\def\confName{CVPR}
\def\confYear{2027}
\graphicspath{{figures/}}

\newcommand{\draftnote}[1]{}
\newcommand{\alex}[1]{}
\newcommand{\sd}[1]{}
\newcommand{\sw}[1]{}
\newcommand{\projecturl}{https://twin-in-the-loop.github.io}

\title{Twin-in-the-Loop:\\
Digital Twins as Persistent Shared State for Multi-Agent Video World Models}
\author{
Byungjun Kim$^{1}$\quad
Hyunsoo Cha$^{1,2}$\quad
Shengze Wang$^{2}$\\
Alex Trevithick$^{2}$\quad
Shalini De Mello$^{2}$\quad
Hanbyul Joo$^{1,3}$\\[0.4em]
$^{1}$Seoul National University\qquad
$^{2}$NVIDIA\qquad
$^{3}$RLWRLD\\[0.5em]
{\small\url{\projecturl}}
}

\begin{document}
\twocolumn[{%
\renewcommand\twocolumn[1][]{#1}%
\maketitle
\begin{center}
  \centering
  \captionsetup{type=figure}
  \includegraphics[width=\textwidth]{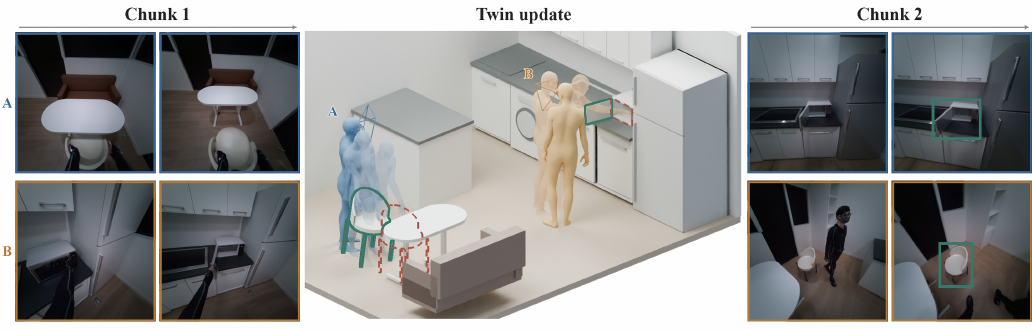}
  \captionof{figure}{\textbf{A shared twin carries both people's changes.}
Using motions from a real two-person capture, our video model generates
A (blue) pulling out a chair and B (orange) opening a microwave.
We read these changes into the shared twin (middle; dashed: before, solid: after)
and render its updated state to condition the next chunk, where each person
sees the other's change.}
  \label{fig:teaser}
\end{center}%
}]

\begin{abstract}
When several people act in a shared virtual world, a change made by one must
persist after it leaves view and appear to everyone who looks later.
Video generators can synthesize realistic interactions, but maintaining
the resulting object states across views and over time remains difficult.
We introduce Twin-in-the-Loop,
which couples a video generator with a shared digital twin: the generator
produces interactions, and the twin stores the resulting object poses.
Given renders of
the twin and the participants' body motions, the generator jointly produces
the two participants' egocentric views. Recovering shared object states from
partial views requires linking the generated observations to the same
object geometry. Our geometry interpreter predicts object IDs, NOCS maps,
and depth to establish correspondences between generated pixels and the
twin's known geometry. We combine these correspondences across views to
recover object poses, which update the twin and condition later views
through its renders.
We construct two-person interaction data with synchronized egocentric
videos and ground-truth object states for training and evaluation.
Our experiments show that updating the twin from generated video makes
later views more consistent with object changes made by another participant.
Our demonstrations in rooms reconstructed from real captures show how
video generation and persistent shared state can support worlds that
evolve through participants' interactions.
\end{abstract}

\section{Introduction}
\label{sec:intro}

Video world models predict how an environment evolves in response to
actions by generating future visual observations
\citep{genie,diamond,vid2world,nwm}. Recent video models
can depict people moving through scenes and manipulating objects
\citep{dwm,egosim}. When several people share such an environment, each
sees only part of the scene and may miss changes made by others.
A multi-agent world model~\citep{solaris,multiworld,shareverse} must
maintain an up-to-date shared scene state
and reflect those changes in each participant's later observations.

To preserve scene consistency across changing viewpoints, prior work has
explored explicit scene representations, such as point clouds, as memory
for future generation \citep{gen3c,voyager,vmem,spmem,memoryforcing}.
EgoSim \citep{egosim} extends this direction to object manipulation by
updating a point-cloud scene from generated egocentric video.
However, as people move through a room, occlusion and viewpoint changes can leave
only parts of a manipulated object visible, making its stored geometry
incomplete. Other approaches let programmed rules or physics
simulation~\citep{mujoco} determine
state changes and use a video model to render the evolving scene
\citep{agentgarten,pwm}. In physics-based replay, recorded body motion and
reconstructed geometry must produce the contacts needed for an intended
interaction. Motion-capture noise or geometric misalignment can disrupt
these contacts, so the simulated response can differ from the intended
manipulation.

Our goal is embodied generative simulation of human--scene interactions
in a shared world. Given human motions, the model should generate
interactions and preserve their effects for any participant's later
observations. This requires associating generated observations with the
correct objects in the twin and recovering their 3D states. Moving
viewpoints and occlusion may reveal different object fragments that are
difficult to relate to the same underlying geometry.

We introduce \emph{Twin-in-the-Loop}, a framework that couples video
generation with a shared digital twin of known object geometry.
The Video Generator jointly produces the participants' videos from renders
of the twin and their body motions. To recover the resulting object
changes, we adapt a pretrained video model as the Geometry Interpreter,
using its spatial and temporal priors to predict videos of object IDs,
normalized object coordinate space (NOCS) maps~\citep{nocs}, and depth.
These predictions connect generated pixels to points on known object
geometry. The Pose Reader combines the resulting 3D correspondences
across views to recover a common pose for each rigid object or articulated
part. The recovered poses update the twin, whose renders condition every
participant's next video chunk.

The twin stores object poses and articulation states in a common 3D scene,
allowing an opened door or a pulled-out drawer to persist out of view
and be rendered for other observers. This preserves the video model's
learned interaction dynamics while retaining their effects across viewpoints
and over time. Recent reconstruction and agentic methods can build interactive twins
\citep{literealityagent,xu2026aha3d,embodiedgenv2,simuscene}.

On synthetic and real two-person interactions, our method recovers object
changes that the tested rule-based and physics-based engines miss.
When one participant changes an object while another looks elsewhere,
updating the shared twin makes the change more likely to appear in the
other's later generated view. Demonstrations in reconstructed
rooms show this shared-state feedback with interactions generated from
real captures (Fig.~\ref{fig:teaser}).

Our contributions are as follows:
\begin{itemize}
  \item We propose Twin-in-the-Loop, a multi-agent video world model that
        combines learned interaction dynamics with persistent shared state
        by writing generated object changes back into a digital twin.
  \item We develop a video-to-twin readout that adapts a pretrained video
        model to infer object IDs, NOCS maps, and depth for recovering
        poses of known objects.
  \item We construct a two-person interaction dataset and a benchmark that
        tests whether changes made by one participant persist in another's
        later observations.
\end{itemize}

\begin{figure*}[t]
  \centering
  \includegraphics[width=\textwidth]{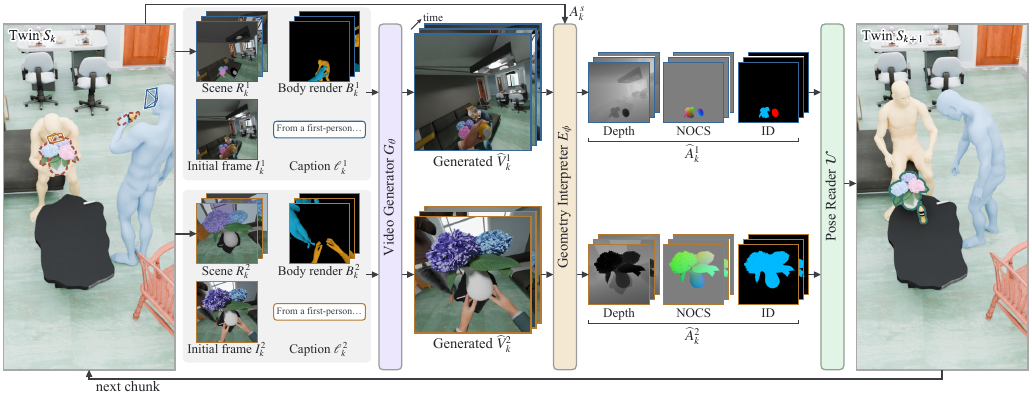}
  \caption{\textbf{Twin-in-the-Loop.} The Video Generator jointly produces
  two egocentric videos from scene and body renders, initial frames, and
  captions. The Geometry Interpreter predicts per-view ID, NOCS, and depth maps
  from the generated RGB and rendered start-state maps, which the Pose
  Reader uses to update object poses in the shared twin.}
  \label{fig:method}
\end{figure*}

\section{Related Work}
\label{sec:related}

\paragraph{Human action-conditioned world models.}
Video world models can generate human--scene interactions conditioned
on hand movements or whole-body motion
\citep{coshand,interdyn,mask2iv,spritehand,hand2world}.
For egocentric generation, models condition on hand geometry and
kinematic trajectories
\citep{egovid,dexsim,egohoi,handsonworld,lome,generatedreality}.
DWM \citep{dwm} introduces scene-action-conditioned video generation using
static scene videos rendered along a camera trajectory and egocentric
hand mesh videos. Our Video Generator builds on this scene/action conditioning.
Other approaches condition on whole-body motion or jointly generate
body motion and first-person video
\citep{peva,playerone,egotwin,anchorworld,egocontrol,egoexowm}.
DeXplicit \citep{dexplicit} conditions video generation on object motion
and deformation predicted from hand trajectories by a learned 3D dynamics model.
These methods primarily model an individual agent's interactions with the scene.
Our model generates human--scene interactions in a persistent shared world,
where changes made by one participant are carried into another's later
observations.

\paragraph{Multi-agent video world models.}
Multi-agent video world models aim to make different agents' observations
consistent with a shared, evolving world.
They coordinate these observations through cross-view attention
\citep{syncammaster,shareverse,metaworld,prismaworld}
and joint action-conditioned generation
\citep{solaris,gammaworld,mira}.
Other approaches coordinate agents through shared memory representations
\citep{multigen,worldweaver} or predict explicit state transitions before
rendering observations \citep{khora,mass}.
MultiWorld \citep{multiworld} uses VGGT \citep{vggt} to refresh shared visual
features from the final images of each generated chunk, without explicitly
maintaining a pose for each known object.
Multiplayer games are a common setting for these models
\citep{solaris,gammaworld,multigen}, with MultiWorld also covering
cooperative robotic manipulation \citep{multiworld}.
Our model generates everyday human--scene interactions as people move
through rooms and manipulate shared objects.
We recover the resulting object poses from their generated videos and
retain them in a shared twin for either participant's later observations.

\paragraph{Memory in video world models.}
In video world models, memory carries scene information beyond the recent
generation context. This information can be retained as past observations
or cached geometry \citep{closetheloop,mosaicmem,wonder}.
View memories retrieve past observations using camera information or
reconstructed surfaces \citep{worldmem,vmem,contextasmemory}.
Other methods maintain spatial caches or dynamic memories
\citep{spmem,memoryforcing,mirage,hybridmemory}, or learn transitions
of a latent 3D scene \citep{persist}.
EgoSim \citep{egosim} updates a point-cloud scene from generated interactions,
retaining each manipulated object's latest observed geometry.
Partial observations can leave this stored geometry incomplete.
Other approaches use programs or physics simulators to maintain and update
world state, and video models to produce realistic observations of that
state \citep{agentgarten,pwm}.
Our approach updates the shared twin to reflect object changes generated
by the video model, then uses the updated state to condition each
participant's later observations.

\section{Method}
\label{sec:method}

\subsection{Problem Formulation}
\label{ssec:setup}

Our goal is to generate two people's egocentric videos of a shared scene
and retain the resulting object changes for later observations.
We are given a digital twin containing a static background and $M$ meshes
in their initial poses $S_0$. Each mesh represents a rigid object or a
rigid part of an articulated object, and its index $j$ stays the same
across views and video chunks. The state $S_k=\{T_{j,k}\}_{j=1}^{M}$ stores
one pose per mesh, where $T_{j,k}\in\mathrm{SE}(3)$ maps its fixed metric
local frame to the common world frame.

For chunk $k$, the inputs are the current scene state $S_k$, the two
people's 3D body motions $H_k$, egocentric camera trajectories $C_k$,
per-view captions $\ell_k$, and optional initial RGB frames $I_k$. The outputs are RGB videos
$\widehat{V}_k$ showing the resulting human--scene interactions from the
two participants' viewpoints, and the updated scene state $S_{k+1}$:
\begin{equation}
  (S_k,H_k,C_k,\ell_k,I_k) \;\mapsto\; (\widehat{V}_k,S_{k+1}).
  \label{eq:task}
\end{equation}
Subsequent chunks use the preceding chunk's last generated frames as $I_k$.
Each pair of RGB videos or rendered conditions contains one video per
participant; the superscript $v\in\{1,2\}$ denotes an individual view.

\subsection{Twin-in-the-Loop Framework}
\label{ssec:framework}

Fig.~\ref{fig:method} shows our Twin-in-the-Loop framework for generating
interactions and updating the shared scene state. The scene's digital
twin supplies a common starting state for both participants. We render
$S_k$ along each camera trajectory in $C_k$ to obtain scene videos $R_k$
and starting-state geometry maps $A_k^s$, holding object poses fixed.
Rendering both 3D bodies with motions $H_k$ from each camera gives
body videos $B_k$. The Video Generator $G_\theta$ jointly denoises both
views, allowing video tokens to attend across views and time within the
chunk:
\begin{equation}
  \widehat{V}_k \sim G_\theta(R_k,B_k,I_k,\ell_k).
  \label{eq:video_generation}
\end{equation}
We recover object state changes from these videos to update the shared
twin for the next chunk. The Geometry Interpreter $E_\phi$ conditions
directly on the generated RGB latents and starting-state geometry maps
$A_k^s$ to predict per-view sequences $\widehat{A}_k^v$ of object IDs,
instance-level normalized object coordinate space (NOCS) maps~\cite{nocs},
and depth. The predicted maps share the modalities and ID labels of
$A_k^s$, but follow the object-state changes in the generated videos.
They represent the scene without people, including
estimates of object surfaces occluded by people. We normalize NOCS
coordinates by the fixed bounding box of each known object part.
We fine-tune a pretrained video model, using its spatial and temporal
priors to interpret objects across
partial and changing views.

The Pose Reader $\mathcal{U}$ uses predicted maps from both views
to align known object geometry with generated observations. At each
pixel, the ID identifies a part, the NOCS value locates a point on its
mesh, and depth places that point in the scene, forming a 3D
correspondence. The reader fits object poses to these correspondences
and writes accepted changes to the shared state $S_{k+1}$.

\subsection{Video-to-Twin State Estimation}
\label{ssec:state_estimation}

\paragraph{From geometry maps to correspondences.}
At each chunk, we assign ID labels to interaction candidates whose bounding
boxes in the current twin are near the supplied hand or foot trajectories.
An ID lookup table maps these chunk-specific IDs to the corresponding
parts in the shared twin.
For a pixel assigned to a part, we undo its NOCS normalization to obtain
a metric point $p$ on the part's local geometry. Backprojecting its depth
with the camera calibration gives the corresponding world point $q$.
We collect these $(p,q)$ pairs from both views, discarding invalid depth
and thin ID regions. Since each view refers to the same local geometry,
different visible surface patches can contribute to one pose estimate.

\paragraph{Recovering the latest observed pose.}
The Pose Reader uses RANSAC~\cite{ransac} to find correspondences consistent
with a rigid transform and refits that transform on the inliers.
For part $j$ and a selected frame window, the candidate pose is
\begin{equation}
  \widehat{T}_{j}
  = \arg\min_{T\in\mathrm{SE}(3)}
    \sum_{(p,q)\in\mathcal{I}_{j}} \|Tp-q\|_2^2,
  \label{eq:pose_fit}
\end{equation}
where $Tp$ transforms a local surface point into the world frame and
$\mathcal{I}_{j}$ is the inlier set. We fit each part's pose from observations
near the chunk boundary, pooling nearby frames when they support a
consistent pose. If these observations do not support a reliable fit,
we use the latest earlier observations with usable correspondences.

\paragraph{Writing the twin.}
The fitted pose replaces the previously stored pose only if enough
correspondences support it, it represents an appreciable movement, and
its median 3D alignment error is less than half the error of the previous pose.
Otherwise, the previous pose is retained. Both errors are computed on
the same predicted correspondences. The inlier and movement thresholds
are given in our Supp.~Mat. For doors and drawers with known joints, estimates
are projected onto those joints, and fits incompatible with the allowed
motion are rejected.
Parts without usable correspondences, including unseen or unlabeled parts,
keep their stored poses. All later views are conditioned on renders of
this updated shared state.

\subsection{Data Construction}
\label{ssec:data_training}
\label{sec:data}

We construct synthetic two-person interactions from the single-person
sequences of TRUMANS~\citep{trumans} and use paired real-world recordings
from ADT~\citep{adt}, which provides digital twin geometry and object
trajectories. Both sources give synchronized observations and corresponding
object states for training and evaluation.

\paragraph{Synthetic interactions.}
We select two temporally disjoint motion segments from the same TRUMANS
session and replay them simultaneously in its shared scene.
Pairs are excluded if the bodies collide or the segments manipulate
the same object. Each actor follows one segment, with a different
character appearance assigned to the second actor.
Each manipulated object follows the trajectory from its associated
segment; other objects keep their poses at the start of the first segment.
Rendering this shared animation from both head cameras provides paired
RGB, body renders, camera trajectories, and object-state annotations.

\paragraph{Paired real-world recordings.}
We align concurrent ADT Aria recordings by capture time, using the
dataset's camera and object trajectories in a shared scene frame.
Registered scene and object geometry supply twin renders and geometry map
targets. We fit SMPL-X~\cite{smplx} to the OptiTrack skeletons and recover
the missing finger articulation from RGB using ACE-Ego-Hand~\cite{aceegohand}.
We render both bodies from each camera to provide body renders.
The annotated object trajectories provide ID, NOCS, and depth supervision
aligned with each RGB view.

\section{Experiments}
\label{sec:experiments}

\paragraph{Datasets.}
We train the Video Generator and baseline video model on paired TRUMANS
and ADT data (Sec.~\ref{sec:data}), supplemented with single-view interaction
videos from TRUMANS, ADT, and HOT3D~\cite{hot3d}.
These RGB models use 20,366 training examples, and the Geometry Interpreter
uses 13,386 TRUMANS and ADT examples with geometry-map supervision.
Our Supp.~Mat. lists the training sources and available conditions and
describes their preprocessing.
For evaluation, we use TRUMANS to assess shared object state and whether changes made
by one person are reflected in another person's observations. Video quality
and object state are evaluated on 170 test pairs, 140 from six rooms unseen in
training and 30 with new interactions in two training rooms.
We select an 89-pair subset from two unseen rooms, where an
object moved by one person is outside the other's field of view or occluded
during manipulation and seen by them later in the same 81-frame clip.
We also evaluate video quality and object state on 78 held-out pairs
of real-world ADT~\cite{adt} recordings.

\paragraph{Baselines.}
We compare Rule and MuJoCo engines coupled to a baseline video model,
as in systems that separate engine state from generative rendering
\citep{agentgarten,pwm}.
Both engines receive the same starting twin and 3D body and hand motions.
Their predicted object trajectories are rendered at every frame to
condition the baseline video model.
The baseline video model uses the same training examples as our Video Generator.
Its scene renders follow reference object trajectories during training
and engine-predicted trajectories at test time.
Our Video Generator instead uses scene renders with objects fixed at
their starting poses throughout each chunk.
All generative comparisons use the same offline inputs:
complete chunk-level body and camera trajectories and captions derived
from the reference clips.
Baseline state scores use engine poses directly, avoiding the readout
errors that affect our recovered poses. For Ours, we score poses
recovered from generated video by the Geometry Interpreter and Pose Reader.

\textbf{Rule} treats an object as held once the thumb and another finger
of a hand mesh stay within 1\,cm of its surface for three
frames; the held object then moves rigidly with that hand until the
fingers move away and stays where it was released.
\textbf{MuJoCo}~\cite{mujoco} uses the same grip test, since replayed
hands cannot exert grasping forces. It simulates contact and gravity
otherwise, so released objects fall and settle.
The contact thresholds are selected on training pairs and fixed.

\paragraph{Implementation details.}
We fine-tune the Video Generator, Geometry Interpreter, and baseline
video model separately from public Cosmos3-Nano~\cite{cosmos3} weights.
We train both RGB models for 8,000 updates and the Geometry Interpreter
for 4,000, with a learning rate of $2\times10^{-5}$ and a batch of 16
samples, each a single view or a synchronized two-view pair.
We train the Geometry Interpreter on $8\times$ NVIDIA H100 GPUs.
Training videos are preprocessed into 81-frame clips at $480\times480$
and approximately 16 fps. All three models use first-frame conditioning
and are trained with the base model's rectified-flow objective.
At evaluation, both RGB models use EMA weights and 35 sampling steps.
The Geometry Interpreter uses 1 step.

\begin{table*}[t]
\centering
\footnotesize
\setlength{\tabcolsep}{2.5pt}
\caption{\textbf{TRUMANS single-chunk results, without feedback.}
Rule and MuJoCo render engine-predicted poses per frame to condition a
baseline video model trained on the same data. Ours reads states from
generated RGB. The last row generates each view independently.}
\label{tab:interaction}
\begin{tabular*}{\textwidth}{@{\extracolsep{\fill}}lccccccccccc@{}}
\toprule
& \multicolumn{3}{c}{Video quality} & \multicolumn{5}{c}{CRS} &
\multicolumn{3}{c}{State (rates in \%)} \\
\cmidrule(lr){2-4}\cmidrule(lr){5-9}\cmidrule(lr){10-12}
Method & PSNR$\uparrow$ & SSIM$\uparrow$ & LPIPS$\downarrow$ & Correct$\uparrow$ & Stale$\downarrow$ &
Omitted$\downarrow$ & Duplicated$\downarrow$ &
\shortstack{Observer\\correct$\uparrow$} & \shortstack{Update\\accuracy$\uparrow$} &
AR$\uparrow$ & \shortstack{Incorrectly\\moved (\%)$\downarrow$} \\
\midrule
Rule & 22.71 & .802 & .153 & .140 & .260 & .209 & .014 & .151 & 20.6 & 26.7 & \textbf{6.1} \\
MuJoCo & 22.68 & .801 & .155 & .209 & .158 & .242 & .019 & .175 & 21.3 & 28.8 & 13.6 \\
Ours & \textbf{23.78} & \textbf{.815} & \textbf{.129} & \textbf{.428} & \textbf{.042} & \textbf{.149} & \textbf{.009} & \textbf{.246} & \textbf{61.5} & \textbf{55.8} & 8.0 \\
\midrule
\shortstack[l]{Ours\\(independent views)} & 23.38 & .811 & .134 & .288 & .158 & .167 & .019 & .095 & 54.3 & 50.7 & 8.8 \\
\bottomrule
\end{tabular*}

\end{table*}

\paragraph{Metrics.}
We evaluate video quality and recovered object poses, and use the Change
Reflection Score (CRS) to assess whether generated views reflect object changes.
We measure generated-video quality using PSNR, SSIM, and LPIPS,
averaging frames 1--80 over both views and then over pairs.
For object state, pose error is the mean distance between corresponding
surface points under the predicted and reference poses, minimized over
the object's symmetries. We evaluate objects that moved and are visible
at the end of the chunk. \emph{Update accuracy} measures recovery relative
to the magnitude of an object's change. It is the fraction of these
objects for which the predicted pose reduces error by more than 75\%
relative to keeping the initial pose.
\mbox{\emph{Average recall (AR)}} measures absolute pose accuracy as
\begin{equation*}
\mathrm{AR}=\frac{1}{10}\sum_{k=1}^{10}\operatorname{Recall}(0.05k),
\end{equation*}
where $\operatorname{Recall}(\tau)$ is the fraction of these objects with
pose error at most $\tau$ times their diameter.
The stationary set contains objects whose reference displacement from
frame 0 to frame 80 is at most 10\% of their diameter under the same
surface-distance measure.
\emph{Incorrectly moved} is the percentage of stationary objects whose
predicted pose error exceeds this tolerance.
We also report update accuracy, since keeping all initial poses gives
0\% Incorrectly moved.

\begin{figure}[t]
  \centering
  \includegraphics[width=\linewidth]{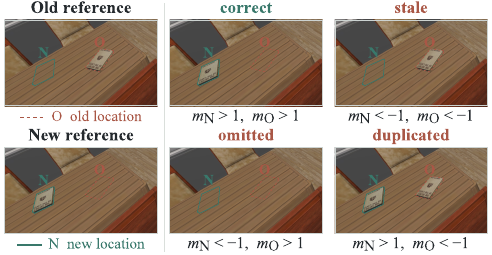}
  \caption{\textbf{Change Reflection Score.} N and O mark where the changed
  object is in the new and the old state. Comparing a generated frame with
  the new- and old-state references inside each region gives one of four
  labels.}
  \label{fig:crs_concept}
\end{figure}
\paragraph{Change Reflection Score (CRS).}
\label{ssec:crs}
CRS tests whether generated observations reflect an object's changed state
by comparing region appearance (schematics in Fig.~\ref{fig:crs_concept}). For each frame,
we render two references from the same camera: $R_{\mathrm{new}}$, the
current ground-truth scene, and $R_{\mathrm{old}}$, with only the target
object returned to its pre-change pose. Let $\mathcal{N}$ and $\mathcal{O}$
be its visible regions at the new and old locations, excluding their overlap.
For generated frame $\widehat{x}$ and region $r\in\{\mathcal{N},\mathcal{O}\}$,
\begin{equation*}
m_r = \mathrm{PSNR}(\widehat{x},R_{\mathrm{new}};r)
    - \mathrm{PSNR}(\widehat{x},R_{\mathrm{old}};r).
\end{equation*}
The object is judged present at the new location when $m_{\mathcal{N}}>1$\,dB
and at the old location when $m_{\mathcal{O}}<-1$\,dB;
margins within $[-1,1]$\,dB are undecided. These decisions give four
appearance-based labels: \emph{correct} (new only), \emph{stale} (old only),
\emph{omitted} (neither), and \emph{duplicated} (both).

For each object-change event and view, we take the most frequent frame
label, marking ties as undecided. A case is eligible when both regions
can be scored in at least half of the frames with an evaluable region.
We report the fraction of eligible cases assigned to each of the four labels,
keeping undecided cases in the denominator. \emph{Observer correct}
is the correct fraction in the other person's view. We evaluate CRS
on TRUMANS only, using the selected subset for single-chunk
evaluation. Full label distributions and region eligibility criteria are
detailed in our Supp.~Mat.

\subsection{Single-Chunk Interaction}
\label{ssec:quant}
\begin{table}[t]
\centering
\footnotesize
\setlength{\tabcolsep}{2.5pt}
\caption{\textbf{ADT single-chunk results.}
The last row generates each view independently.}
\label{tab:adt}
\begin{tabular*}{\columnwidth}{@{\extracolsep{\fill}}lcccccc@{}}
\toprule
& \multicolumn{3}{c}{Video quality} & \multicolumn{3}{c}{State (rates in \%)} \\
\cmidrule(lr){2-4}\cmidrule(lr){5-7}
Method & PSNR$\uparrow$ & SSIM$\uparrow$ & LPIPS$\downarrow$ &
\shortstack{Update\\acc.$\uparrow$} &
AR$\uparrow$ & \shortstack{Inc.\\moved$\downarrow$} \\
\midrule
Rule & 25.78 & .795 & .108 & 20.6 & 18.8 & \textbf{0.0} \\
MuJoCo & 25.91 & \textbf{.796} & .106 & 27.7 & 20.8 & 1.3 \\
Ours & \textbf{26.17} & \textbf{.796} & \textbf{.102} & \textbf{52.9} & \textbf{31.6} & 0.8 \\
\midrule
\shortstack[l]{Ours\\(independent views)} & 25.49 & .776 & .108 & 55.5 & 34.2 & 1.3 \\
\bottomrule
\end{tabular*}
\end{table}

\begin{figure*}[t]
  \centering
  \includegraphics[width=\textwidth]{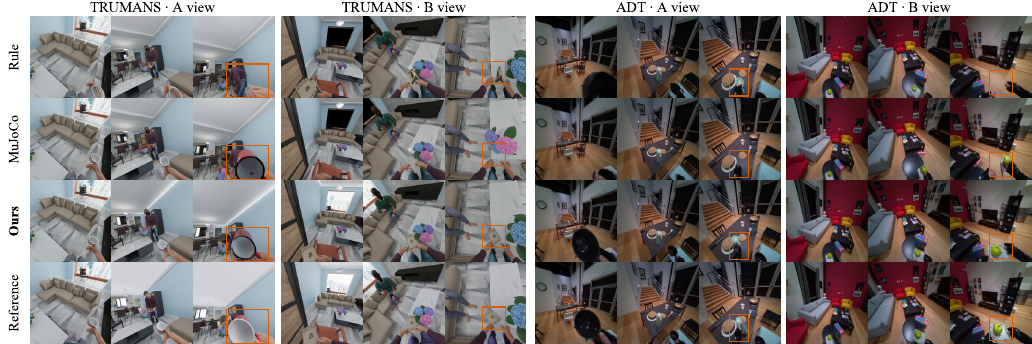}
  \caption{\textbf{Single-chunk interactions from both views.} Each group
  shows three frames from the labeled dataset and participant, with rows
  ordered Rule, MuJoCo, Ours, and Reference. Boxes in the last frame highlight the
  object handled in each view, with identical bounds enclosing its visible
  extent across all four rows.}
  \label{fig:single_chunk_qual}
\end{figure*}
Tables~\ref{tab:interaction} and~\ref{tab:adt} evaluate single-chunk
generation and state recovery without feedback.
On TRUMANS, Ours improves all video-quality measures over both engine
baselines. Reading poses from generated video raises update accuracy to
61.5\%, above MuJoCo's 21.3\%.
CRS assigns Ours the highest correct fraction (.428), the lowest stale
fraction (.042), and the fewest omitted and duplicated observations.
It also has the highest correct fraction in the other person's views.

On ADT (Table~\ref{tab:adt}), Ours has slightly better PSNR and LPIPS and
higher update accuracy and AR than both engine baselines. Its update
accuracy reaches 52.9\%, versus 27.7\% for MuJoCo and 20.6\% for Rule.
Rule triggers updates only when its hand-contact conditions are met.
It has the lowest Incorrectly moved rate on both datasets, but reaches
only 20.6\% update accuracy on each.
Fig.~\ref{fig:single_chunk_qual} compares generated interactions on both datasets.

Generating each view independently lowers CRS consistency and update
accuracy on TRUMANS (Table~\ref{tab:interaction}). On ADT, independent
generation yields slightly higher update accuracy, but lower video
fidelity and more incorrect updates to stationary objects
(Table~\ref{tab:adt}).
Training on single views still yields lower TRUMANS update accuracy and
CRS correct than joint generation (our Supp.~Mat.).

\subsection{Delayed Observation Across People}
\label{ssec:qual}
\begin{table}[t]
\centering
\footnotesize
\setlength{\tabcolsep}{4pt}
\caption{\textbf{Delayed observation across people.}
Both metrics score the later observer, using 55 eligible cases for CRS
and 65 events for re-observation LPIPS.
GT twin uses reference poses at the chunk boundary.}
\label{tab:delayed}
\begin{tabular}{@{}lccc@{}}
\toprule
Method & \shortstack{Re-observation\\region LPIPS$\downarrow$} &
\shortstack{CRS\\Correct$\uparrow$} & \shortstack{CRS\\Stale$\downarrow$} \\
\midrule
No update & .409 & .182 & .291 \\
Single long video & .404 & .164 & .127 \\
Rule state & .405 & .218 & .182 \\
MuJoCo state & .401 & .291 & .127 \\
Ours w/o NOCS maps & .383 & .291 & .073 \\
Ours & \textbf{.373} & \textbf{.400} & \textbf{.036} \\
\midrule
GT twin (diagnostic) & .338 & .455 & .000 \\
\bottomrule
\end{tabular}

\end{table}

\begin{figure}[t]
  \centering
  \includegraphics[width=\columnwidth]{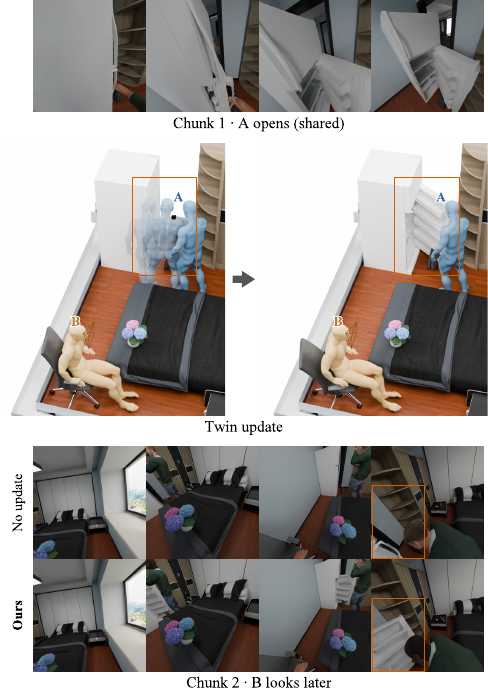}
  \caption{\textbf{Delayed observation.} In chunk 1, A opens the refrigerator
  while B faces away (middle: the twin before and after the update,
  from a fixed 3D view). When B turns to it in chunk 2, the door is open with
  Ours and closed without the update.}
  \label{fig:delayed_compare}
\end{figure}
Table~\ref{tab:delayed} evaluates one recovered twin update followed by the
other participant's later observations in 62 sequences from held-out
TRUMANS motion sessions. Each 161-frame sequence is split into two
81-frame chunks sharing frame 80.
The \emph{Rule state} and \emph{MuJoCo state} rows use poses predicted by
their respective engines at the chunk boundary to condition our generator.
In Tables~\ref{tab:interaction} and~\ref{tab:adt}, the engines instead
supply a full pose trajectory to a separate baseline video model.
Re-observation LPIPS compares reference-object crops when the object
becomes visible again.
Except for Single long video, all rows share the first chunk and its last
RGB frames; only the object poses conditioning chunk 2 differ.
Sequence selection, crop selection, and LPIPS aggregation are detailed
in our Supp.~Mat.

\begin{figure}[ht]
  \centering
  \includegraphics[width=\columnwidth]{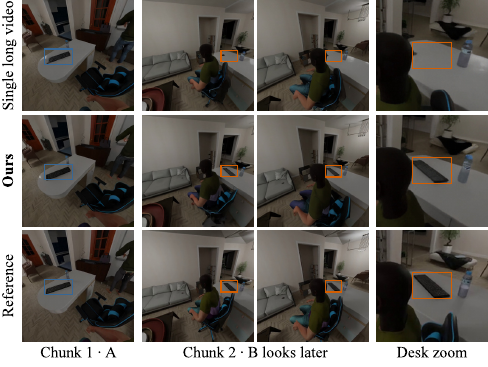}
  \caption{\textbf{Forgetting without a twin update.} In chunk 1, A moves the
  keyboard along the desk, and all three videos show it at its new place at
  the end of the chunk (blue boxes).
  When B looks at the desk in chunk 2 (orange boxes; right: zoom), the single
  long video has lost it, while Ours keeps it as in the reference.}
  \label{fig:long_video}
\end{figure}

Compared with \emph{No update}, updating the twin reduces stale observations
from 29.1\% to 3.6\% and increases correct observations from 18.2\% to 40.0\%.
Ours also has more correct and fewer stale observations than \emph{Rule state}.
\emph{MuJoCo state} gives 29.1\% correct observations and 12.7\% stale ones.
Ours also has lower LPIPS.
Fig.~\ref{fig:delayed_compare} shows the effect of a twin update on
another person's later view.
\emph{Single long video} generates both chunks as one 161-frame video,
twice the 81-frame training length, with initial scene conditions
and no twin update, so the change can persist only through video context.
Relative to No update, it reduces stale observations to 12.7\% but increases
omissions from 16.4\% to 30.9\% (Fig.~\ref{fig:long_video}). Correct rates do not improve.

The ordering of correct observations is preserved with a second generation
seed and in a method-blinded human audit.
In the audit, Ours exceeds MuJoCo state by 14.5 percentage points in
correct observations.
The audit supports the method ranking but does not validate individual
CRS labels, as four-way agreement is 54.9\% ($\kappa=0.34$) across the
102 items decided by both. Seed-wise results and the human-audit procedure
are reported in our Supp.~Mat.
With reference boundary poses, the GT twin diagnostic yields 45.5\%
correct observations and no stale ones. The remaining observations are
omitted, duplicated, or undecided despite the supplied correct state,
reflecting errors in second-chunk generation or scoring.

\paragraph{Real capture.}
We build an approximate twin of each captured room from its Aria recordings,
following the agentic real-to-sim approach of AHa-3D~\cite{xu2026aha3d}:
a coding agent fits walls and furniture to the camera poses and point
clouds from Project Aria~\cite{projectaria} and adds hinged doors and
drawers. We use OmniEgoCap~\cite{omniegocap} to estimate body motion from
head trajectories and hand tracking.
Fig.~\ref{fig:teaser} and a same-wearer re-observation example in our Supp.~Mat.
are qualitative and are not scored with CRS.
We apply a generator variant trained with additional real egocentric
clips, without fine-tuning on these rooms. In both examples, the first
chunk starts without initial RGB frames, and the second continues from
the first chunk's last generated frames.

\subsection{Ablation Study}
\label{ssec:ablation}
\begin{table}[t]
\centering
\footnotesize
\setlength{\tabcolsep}{4pt}
\caption{\textbf{Pose recovery comparisons.}
Geometry maps come directly from ground truth (GT maps) or are predicted
from ground-truth (GT RGB) or generated (Gen. RGB) videos.
TRUMANS uses the 89-pair co-observation subset.}
\label{tab:aux}
\begin{tabular}{@{}lcccccc@{}}
\toprule
& \multicolumn{3}{c}{TRUMANS} & \multicolumn{3}{c}{ADT} \\
\cmidrule(lr){2-4}\cmidrule(lr){5-7}
Variant & \shortstack{GT\\maps} & \shortstack{GT\\RGB} & \shortstack{Gen.\\RGB} &
\shortstack{GT\\maps} & \shortstack{GT\\RGB} & \shortstack{Gen.\\RGB} \\
\midrule
\multicolumn{7}{@{}l}{\emph{Update accuracy (\%)}$\uparrow$} \\
w/o IDs & 69.1 & 54.4 & 47.0 & 74.2 & 53.5 & 44.5 \\
w/o NOCS maps & 75.8 & 63.8 & 45.6 & 84.5 & 71.0 & 48.4 \\
w/o depth & 88.6 & 61.7 & 42.3 & 92.9 & 65.2 & 45.2 \\
EgoSim-inspired~\cite{egosim} & 74.5 & 65.8 & 47.7 & 84.5 & 67.1 & 46.5 \\
FoundationPose~\cite{foundationpose} & -- & -- & 26.8 & -- & -- & 16.8 \\
Full (Ours) & \textbf{98.0} & \textbf{78.5} & \textbf{59.1} & \textbf{96.8} & \textbf{78.7} & \textbf{52.9} \\
\midrule
\multicolumn{7}{@{}l}{\emph{Incorrectly moved (\%)}$\downarrow$} \\
w/o IDs & 21.1 & 28.4 & 28.8 & 4.7 & 5.7 & 5.6 \\
w/o NOCS maps & 0.6 & 9.3 & 8.9 & 0.4 & 1.7 & 1.8 \\
w/o depth & 1.2 & 8.3 & 7.7 & 0.2 & 1.7 & 1.8 \\
EgoSim-inspired~\cite{egosim} & 25.4 & 29.8 & 28.8 & 4.1 & 4.9 & 5.2 \\
FoundationPose~\cite{foundationpose} & -- & -- & 24.5 & -- & -- & 5.1 \\
Full (Ours) & \textbf{0.2} & \textbf{7.1} & \textbf{6.7} & \textbf{0.1} & \textbf{1.0} & \textbf{0.8} \\
\bottomrule
\end{tabular}

\end{table}

\paragraph{Geometry maps.}
Table~\ref{tab:aux} varies the Pose Reader's input geometry maps with both
trained models fixed. Inputs are ground-truth geometry maps or predictions from
reference or generated RGB, allowing us to compare readout with and
without generation errors. Without NOCS maps, we fit meshes to ID-selected
depth points using iterative closest point. Without depth, we fit NOCS
points to their camera rays. Without IDs, we match NOCS points against
each candidate mesh before fitting. Accurate geometry maps allow the full reader
to recover nearly all moved objects. Removing IDs or NOCS maps causes
the largest drops with ground-truth inputs, whereas depth removal has a
larger effect when inputs are estimated. On generated video, every modality
removal lowers update accuracy. The EgoSim-inspired row~\cite{egosim}
fits known meshes to the latest ID-selected depth points and accepts
the poses without a movement test. It also lowers accuracy.
Both this variant and removing IDs increase stationary-object errors on
generated TRUMANS video. We also compare with FoundationPose~\cite{foundationpose},
a 6D object pose estimation and tracking method. Using our predicted depth
and IDs, it achieves lower update accuracy than our Pose Reader on both
datasets (Table~\ref{tab:aux}). Updating the twin with poses recovered without
NOCS maps also reduces correct observations in the next generated chunk
(Table~\ref{tab:delayed}).
Our Supp.~Mat. gives fitting details, confidence intervals, and additional
FoundationPose comparisons.

\paragraph{Combining views for readout.}
With generated videos and predicted geometry maps fixed, we read poses
from either view alone or both together. Combining both views improves
single-chunk update accuracy on both datasets. Per-view scores and
paired intervals are in our Supp.~Mat.

\begin{table}[t]
\centering
\footnotesize
\setlength{\tabcolsep}{3pt}
\caption{\textbf{Generating RGB and geometry maps together.}
A single model generates RGB, ID, NOCS, and depth videos simultaneously,
whereas Ours generates RGB first and then predicts geometry maps with a
separate interpreter. We evaluate on the pairs of Tables~\ref{tab:interaction}
and~\ref{tab:adt} and report time per two-view chunk on one H100.}
\label{tab:generation_design}
\begin{tabular*}{\columnwidth}{@{\extracolsep{\fill}}lccccc@{}}
\toprule
& & \multicolumn{2}{c}{Update acc.$\uparrow$} &
\multicolumn{2}{c}{AR$\uparrow$} \\
\cmidrule(lr){3-4}\cmidrule(lr){5-6}
Method & Time (s)$\downarrow$ & TRUMANS & ADT & TRUMANS & ADT \\
\midrule
Single model & 129.1 & 60.5 & 49.0 & 51.3 & 21.1 \\
Ours & \textbf{69.7} & \textbf{61.5} & \textbf{52.9} & \textbf{55.8} & \textbf{31.6} \\
\bottomrule
\end{tabular*}
\end{table}

\paragraph{Separate generation and interpretation.}
Table~\ref{tab:generation_design} compares our Video Generator and Geometry
Interpreter with a single model that generates RGB, ID, NOCS, and depth
videos together. With the same 8,000 training updates, the single model
gives no clear gain in update accuracy and has lower AR, while taking
longer per two-view chunk. Our Supp.~Mat. reports paired comparisons
and a matched-conditioning control.

\section{Conclusion}
\label{sec:conclusion}
We propose Twin-in-the-Loop, a framework for multi-agent video world models
that combines learned interaction dynamics with a persistent shared digital
twin. A video model generates human--scene interactions, and object changes
recovered from its videos update the twin to condition subsequent views.
Our experiments show that this feedback helps carry one participant's
changes into another participant's later observations.

\noindent\textbf{Limitations.} Our method relies on known object geometry
and stores rigid poses and articulation states. The twin does not represent
deformation or fluid motion, such as liquid flowing from a container.
Small or poorly observed objects can also leave outdated poses.
Extending the twin to richer object states could allow these changes to
persist across observations and support a wider range of interactions.

{
\small
\bibliographystyle{ieeenat_fullname}
\bibliography{references}
}

\clearpage
\appendix
\setcounter{section}{0}
\setcounter{figure}{0}
\setcounter{table}{0}
\setcounter{equation}{0}
\renewcommand{\thesection}{\Alph{section}}
\renewcommand{\thetable}{S\arabic{table}}
\renewcommand{\thefigure}{S\arabic{figure}}
\twocolumn[{%
\begingroup
  \centering
  \Large\textbf{\thetitle}\\
  \vspace{0.5em}Supplementary Material\\
  \vspace{1.0em}\par
\endgroup
}]
\begin{table*}[t]
\centering
\small
\setlength{\tabcolsep}{4pt}
\caption{\textbf{Reader view ablation.} The generated RGB and predicted
geometry maps are fixed; only the views supplied to the reader change.}
\label{tab:supp_views}
\begin{tabular}{@{}llccccc@{}}
\toprule
& & \multicolumn{2}{c}{Visible in either view} &
\multicolumn{2}{c}{Visible in both views} & \\
\cmidrule(lr){3-4}\cmidrule(lr){5-6}
Dataset & Views & Update acc.$\uparrow$ & AR$\uparrow$ &
Update acc.$\uparrow$ &
AR$\uparrow$ & Incorrectly moved (count)$\downarrow$ \\
\midrule
TRUMANS & A only & 37.1 & 40.5 & 47.8 & 53.5 & \textbf{59} \\
 & B only & 36.8 & 40.5 & 43.4 & 51.0 & 66 \\
 & A+B & \textbf{61.5} & \textbf{55.8} & \textbf{70.8} & \textbf{71.1} & 75 \\
\midrule
ADT & A only & 25.2 & 19.0 & 33.3 & 22.8 & 45 \\
 & B only & 37.4 & 20.4 & 30.6 & 17.8 & 38 \\
 & A+B & \textbf{52.9} & \textbf{31.6} & \textbf{44.4} & \textbf{32.8} & \textbf{30} \\
\bottomrule
\end{tabular}
\par\smallskip
\begin{minipage}{\textwidth}\footnotesize
Update accuracy and AR are percentages.
The either/both populations contain 291/113 moved objects on TRUMANS
and 155/36 on ADT. Incorrectly moved uses all stationary objects:
937 on TRUMANS and 3,563 on ADT.
\end{minipage}
\end{table*}

\begin{table*}[t]
\centering
\small
\setlength{\tabcolsep}{4pt}
\caption{\textbf{Reading both views versus one.} Paired differences in update
accuracy, A+B minus one view, in percentage points.}
\label{tab:supp_views_intervals}
\begin{tabular}{@{}llcc@{}}
\toprule
Dataset & Visibility population & A+B minus A only & A+B minus B only \\
\midrule
TRUMANS & Either view & $+24.4\;[+19.4, +30.1]$ & $+24.7\;[+19.1, +30.7]$ \\
 & Both views & $+23.0\;[+14.2, +32.0]$ & $+27.4\;[+18.0, +36.8]$ \\
\midrule
ADT & Either view & $+27.7\;[+21.6, +34.0]$ & $+15.5\;[+9.4, +22.1]$ \\
 & Both views & $+11.1\;[+3.0, +20.0]$ & $+13.9\;[+0.0, +30.0]$ \\
\bottomrule
\end{tabular}
\end{table*}

\section{Implementation Details}
\label{sec:supp_implementation}

\begin{figure*}[t]
  \centering
  \includegraphics[width=\textwidth]{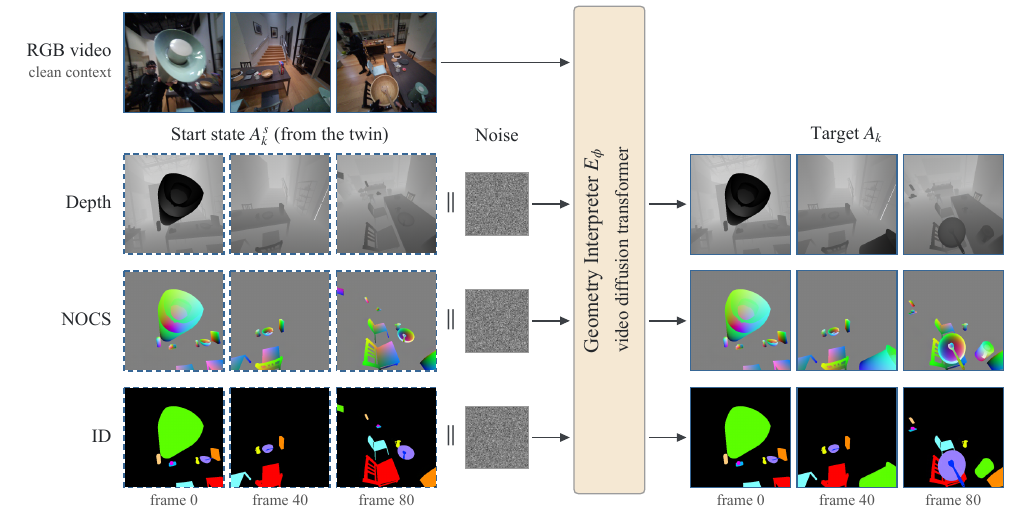}
  \caption{\textbf{Geometry Interpreter training.} $E_\phi$ is trained to denoise the ID, NOCS and depth videos toward the target $A_k$, with the RGB video as clean context and the matching starting-state map $A_k^s$ (dashed) as a channel condition; both views are processed together.}
  \label{fig:supp_interpreter_block}
\end{figure*}

\begin{figure*}[t]
  \centering
  \includegraphics[width=\textwidth]{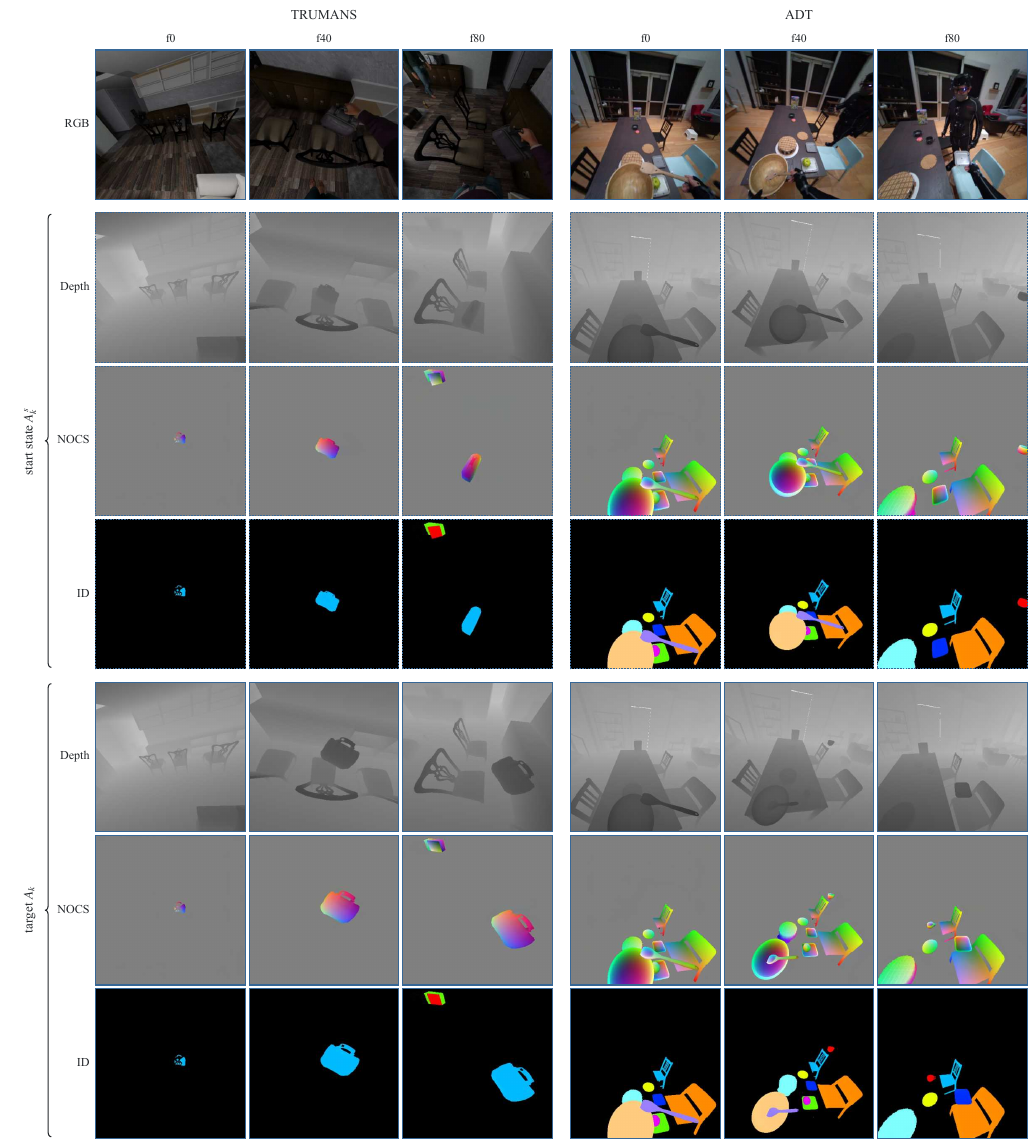}
  \caption{\textbf{Geometry Interpreter training data.} For TRUMANS and ADT training clips at frames 0, 40 and 80, the inputs are RGB video and starting-state geometry maps $A_k^s$ rendered from the twin (dashed), with objects held at their initial poses; the targets are the ground-truth maps $A_k$ (depth, NOCS maps and IDs) along the annotated object trajectories.}
  \label{fig:supp_interpreter_io}
\end{figure*}

\paragraph{Training.}
We fine-tune the Video Generator and Geometry Interpreter separately,
each in one run on its full training mixture with latent flow matching.
The velocity prediction loss applies to generated frames and views,
excluding clean conditioning frames and views.
The Video Generator receives body or hand renders and scene renders when
a scene twin is available (Table~\ref{tab:supp_training_sources}).
The Geometry Interpreter predicts ID, NOCS, and depth videos rendered
along annotated object trajectories, conditioned on dataset RGB and
rendered geometry maps of the starting state (Figs.~\ref{fig:supp_interpreter_block} and~\ref{fig:supp_interpreter_io}). We perturb the RGB conditioning latents
with noise during training. Object poses supply the rendering supervision;
the models are not trained with a direct pose loss. Chunk captions are
generated from the recorded videos and shared across all generative
comparisons.

\paragraph{Geometry-map encoding.}
Each map uses three channels in $[-1,1]$ and the video model's VAE.
IDs use a fixed color palette with black background. Decoding first
rejects pixels whose maximum RGB channel in $[0,1]$ is below 0.5,
then normalizes by that maximum and selects the nearest palette color.
NOCS maps linearly encode local coordinates within each part's bounding
box, padded by 1\,cm on each side; the decoded ID selects the box for
conversion back to metric coordinates.
Depth encodes log camera-axis distance over 0.1--20\,m, repeated across
the three channels. We average decoded channels, invert the mapping,
and discard depths above 19\,m as background.
At each chunk, ID candidates are parts whose starting-state bounding boxes
come within 20\,cm of a given hand or foot joint trajectory, keeping
at most the 16 nearest parts. Unselected parts retain their stored poses.

\paragraph{Rule and MuJoCo engines.}
Both engines take the frame-0 object poses, the twin meshes, and the two
people's SMPL-X bodies with articulated fingers over the 81 frames,
using recorded motion on TRUMANS and motion-capture fits with
video-estimated fingers on ADT. Neither engine uses later object poses
or contact labels.
The rule measures distances from hand-mesh vertices to each object's
sampled surface at its current pose. An object attaches to a hand once
the thumb and another finger are both within 1\,cm for 3 consecutive
frames, then follows the hand rigidly. Once either distance exceeds
2.5\,cm for 3 consecutive frames, the object is released and stays in place,
unless another hand has already met the three-frame contact condition
and takes it over at release.
Chairs move only in the floor plane; the base follows the seat's
horizontal translation, not its rotation. Doors and drawers attach
when any hand vertex is within 1\,cm for 3 consecutive frames and follow
the index fingertip about a hinge or slide axis fitted per asset on
training trajectories. Every door and drawer in the TRUMANS test rooms
has a fitted axis.
We select among 24 settings on 600 TRUMANS training pairs (distance 1, 2
or 3\,cm, 1 or 3 frames, release ratio 1.5 or 2.5, and grip or any
contact), maximizing the number of moved objects within 10\% of their
diameter minus incorrectly moved objects, and fix the thresholds before
evaluation. None of the 600 pairs is in the test set. ADT uses the same
setting across its 78 evaluation pairs. For ADT chair floor motion, we
first align the body's upward axis with $+z$.
MuJoCo replays the bodies as kinematic capsules along the SMPL-X bones,
fingers included, and simulates the objects under gravity and contact
with the same grip attachment and thresholds, using convex
decompositions for collision. Doors and drawers use joints fitted to
training poses.
Both engines are limited mainly by the recorded hand data rather than by
their thresholds. Without the grip test, MuJoCo reaches 0\% update accuracy
on ADT, because the replayed hands follow recorded poses and exert no
grasping force. Conversely, when we derive attach and release times and
the holding hand from the reference object motion, rigid attachment still
places only 14 of the 84 moved hand-held objects on the 89 TRUMANS
co-observation pairs within 10\% of their diameter at frame 80 (the tuned
rule: 3).

\paragraph{Pose Reader.}
An object region must retain at least 10 pixels after a two-pixel erosion;
we then use its valid-depth pixels, sampling at most 3,000 correspondences
per object, frame, and view. RANSAC samples 200 three-point hypotheses.
An available last-frame fit takes precedence if the corresponding surface
patch shifts by more than 2\,cm over the last four frames.
Otherwise, a fit pooled over 16 frames is accepted when its median
residual on the last four frames is at most 1.25 times
that of the four-frame fit plus 1\,mm.
If the boundary has no usable fit, we search backward through
nonoverlapping four-frame groups for the latest usable fit.
The update's residual comparison uses the last four frames for
a pooled fit, the last frame for a last-frame fit, or the selected
earlier group otherwise.

\paragraph{CRS settings.}
An event specifies a target object, the acting and observing participants,
and the change and observation times. We score it separately from each
participant's view.
CRS uses $480\times480$ images. Margins in $[-1,1]$\,dB are undecided;
a region cannot support a label when the PSNR between its two
reference hypotheses exceeds 30\,dB. We remove the overlap between new
and old regions with a one-pixel border, and dilate the remaining
regions by two pixels for PSNR. The minimum region area is 16 pixels
at the original raster resolution, scaled by the area ratio when
resizing to $480\times480$. We apply no spatial shift search.
An observation is eligible when both regions are evaluable in at least
half of the frames with at least one evaluable region.
It takes its most frequent frame label; ties are undecided.
An eligible observation can receive a one-region label if its most
frequent frame label indicates presence or absence in only one region.
We report these separately from undecided ones and keep both in the
denominator.
These settings are shared by Tables~1 and~3.

\paragraph{Single-chunk evaluation.}
Table~1 evaluates state on 291 moved, visible and 937 stationary TRUMANS
objects; Table~2 uses 155 moved and 3,563 stationary ADT objects.
The TRUMANS reference-video readout in Table~4 uses the 89 pairs with
CRS events, containing 149 moved, visible and 493 stationary objects,
with joint constraints disabled.
Of 306 observations, 215 are eligible for four-way evaluation, including
126 in the other person's view. Table~\ref{tab:supp_crs_distribution}
reports the complete label distribution. The correct fraction on
reference video is .967. Intervals throughout are paired 95\% bootstrap
intervals over pairs or clips, with 2,000 resamples unless noted.
\begin{table}[t]
\centering
\small
\caption{\textbf{Complete CRS label distribution.} Fractions use the
215 eligible observations in Table~1 and sum to one for each method.}
\label{tab:supp_crs_distribution}
\begin{tabular}{@{}lccc@{}}
\toprule
Label & Rule & MuJoCo & Ours \\
\midrule
Correct$\uparrow$ & .140 & .209 & \textbf{.428} \\
Stale$\downarrow$ & .260 & .158 & \textbf{.042} \\
Omitted$\downarrow$ & .209 & .242 & \textbf{.149} \\
Duplicated$\downarrow$ & .014 & .019 & \textbf{.009} \\
Undecided & .358 & .353 & .372 \\
One-region$\downarrow$ & .019 & .019 & \textbf{.000} \\
\bottomrule
\end{tabular}
\end{table}

\section{State Readout Comparisons}
\label{sec:supp_readout}

\paragraph{Accepting a state update.}
A fit requires at least 30 inliers within 1\,cm. It replaces the stored
pose only if the centroid moves at least 2\,cm or the orientation changes
by at least $5^\circ$, and its median correspondence residual is less
than half that of the stored pose.

\paragraph{Joint constraints.}
Tables~1--3 constrain TRUMANS doors and drawers to their joints; Table~4
disables these constraints. Chair poses are kept as read, and the
evaluated ADT objects have no joints.

\paragraph{Geometry map variants.}
We discard one predicted modality only when reading the object state;
the generator and interpreter are unchanged.
Without NOCS maps, we fit the known object geometry to the depth points
selected by its IDs using iterative closest point (ICP). Without depth,
we fit the pose using the local surface points and their camera rays.
Without IDs, we match predicted local surface coordinates against each
candidate object's geometry before fitting its pose. We evaluate
ground-truth geometry maps and predictions from reference or generated
videos with the state metrics of Tables~1 and~2, and
Table~\ref{tab:supp_aux_intervals} gives paired intervals for the
update-accuracy changes on generated RGB in Table~4.
\begin{table}[t]
\centering
\caption{\textbf{Paired changes in update accuracy.} Differences are variant
minus full reader on generated RGB, in percentage points, with paired
95\% bootstrap intervals.}
\label{tab:supp_aux_intervals}
\footnotesize
\setlength{\tabcolsep}{3pt}
\begin{tabular}{@{}lcc@{}}
\toprule
Reader variant & TRUMANS & ADT \\
\midrule
w/o IDs & $-12.1\;[-19.5,-4.5]$ & $-8.4\;[-13.7,-3.4]$ \\
w/o NOCS maps & $-13.4\;[-20.0,-7.2]$ & $-4.5\;[-9.3,0.0]$ \\
w/o depth & $-16.8\;[-23.9,-10.5]$ & $-7.7\;[-13.5,-2.0]$ \\
EgoSim-inspired & $-11.4\;[-18.1,-4.6]$ & $-6.5\;[-11.0,-2.1]$ \\
\bottomrule
\end{tabular}
\end{table}

\paragraph{EgoSim-inspired update.}
EgoSim~\cite{egosim} updates its scene memory with the latest observed
partial points. Our adaptation uses IDs and depth to fit each object's
pose at the last frame in which it is observed, and accepts that pose
without testing whether the object moved. It retains the known full mesh
instead of partial points so that the result can be scored by object pose.

\paragraph{Updating without NOCS maps.}
The Ours w/o NOCS maps condition in Table~3 uses the Table~4 reader
without NOCS maps on the same first-chunk estimates, with everything else
fixed.
View fusion, temporal selection, joint projection, and acceptance
thresholds match the full reader, but motion detection uses median
depth-point shift rather than local-patch shift, and acceptance uses
point-to-mesh rather than correspondence residuals.
Relative to Ours, it lowers correct observations by 10.9 percentage
points ($[-22.0,-1.8]$) and raises LPIPS by .010 ($[-.002,+.023]$).

\begin{table*}[t]
\centering
\small
\setlength{\tabcolsep}{5pt}
\caption{\textbf{FoundationPose comparisons.} Each method uses the same
known geometry, initial poses, cameras, and population (89 TRUMANS and
78 ADT pairs), with TRUMANS joint constraints disabled.
Reference-RGB rows are diagnostic; the full reader uses geometry maps
predicted from each RGB source.}
\label{tab:supp_foundationpose}
\begin{tabular}{@{}llcccc@{}}
\toprule
& & \multicolumn{2}{c}{TRUMANS} & \multicolumn{2}{c}{ADT} \\
\cmidrule(lr){3-4}\cmidrule(lr){5-6}
RGB & Method & \shortstack{Update accuracy\\(\%)$\uparrow$} &
\shortstack{Incorrectly moved\\(count)$\downarrow$} &
\shortstack{Update accuracy\\(\%)$\uparrow$} &
\shortstack{Incorrectly moved\\(count)$\downarrow$} \\
\midrule
Generated & Full reader & \textbf{59.1} & \textbf{33} & \textbf{52.9} & \textbf{30} \\
Generated & FP + our depth/IDs & 26.8 & 121 & 16.8 & 182 \\
\midrule
Reference & Full reader & 78.5 & 35 & 78.7 & 36 \\
Reference & FP + GT depth/masks & 42.3 & 70 & 38.1 & 98 \\
\bottomrule
\end{tabular}
\end{table*}

\begin{figure*}[t]
  \centering
  \includegraphics[width=\textwidth]{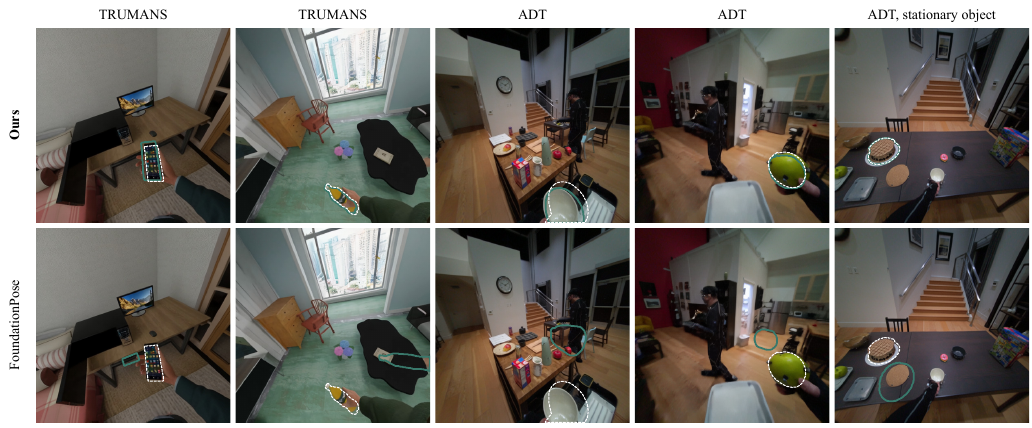}
  \caption{\textbf{Object pose recovery from generated video.} Full
  frame-80 views show one target per column, with recovered poses in green
  solid outlines and ground-truth poses in white dashed outlines.
  FoundationPose with our interpreter's depth and IDs displaces the hand-held
  objects and the stationary cake, while Ours stays closer to the
  ground-truth poses.}
  \label{fig:supp_foundationpose_qual}
\end{figure*}

\paragraph{FoundationPose conditions.}
We supply FoundationPose~\cite{foundationpose} with the same known object
meshes, initial poses, cameras, and evaluation population as our reader.
For generated RGB, we use our interpreter's depth and IDs without NOCS
maps. A second condition uses reference RGB with ground-truth depth
and masks. Table~\ref{tab:supp_foundationpose} reports both conditions
alongside the full reader with the corresponding RGB source.
Fig.~\ref{fig:supp_foundationpose_qual} compares selected results from
the full reader and FoundationPose using our estimated depth and IDs.

An observation is used only if its mask contains at least 30 valid depth
pixels. Native tracking uses RGB-D with FoundationPose's default tracking settings
(two refinement iterations). We track each view independently, choose each
object's latest accepted observation, and apply no movement test, so its
incorrectly moved counts are not directly comparable with the full reader's. Ground-truth depth and masks omit people
although RGB contains them.

\section{Generating and Reading One or Two Views}
\label{sec:supp_views}

Table~\ref{tab:supp_views} keeps the predicted geometry maps fixed and
varies only the views supplied to the reader: A, B, or A+B. A+B equals the
Ours rows of Tables~1 and~2.

All readings use the same 170 TRUMANS pairs and 78 ADT pairs. Moved objects must occupy at least 200 pixels in the frame-80
reference ID image in either or both views; stationary objects have no
visibility filter. Reading both views raises update accuracy in both
populations on both datasets (Table~\ref{tab:supp_views_intervals}).

\paragraph{Generating each view alone.}
Table~\ref{tab:supp_generation_views} compares joint generation (Ours),
the same Video Generator run independently for each view, and Single,
a generator trained on the same data with paired examples split into
single-view examples and used to generate each view separately.
Single is trained for 8,000 updates. All three use the same evaluation
pairs, captions, rendered conditions, Geometry Interpreter, and Pose
Reader. The Ours and independent-view rows are those of Tables~1 and~2.
Compared with Ours, Single lowers TRUMANS update accuracy by
7.2 percentage points (paired 95\% interval $[-11.6,-2.9]$) and CRS
correct by .098 ($[-.167,-.031]$).
On ADT, independent generation reaches higher update accuracy and AR than
joint generation (55.5 versus 52.9 and 34.2 versus 31.6), while joint
generation keeps higher video fidelity and fewer incorrect moves.

\begin{table*}[t]
\centering
\small
\setlength{\tabcolsep}{3pt}
\caption{\textbf{Single-chunk comparison of view generation and EgoSim.}
Single is trained and evaluated on individual views; Ours (independent views)
runs our jointly trained generator one view at a time. Video and state scores
use 170 TRUMANS and 78 ADT pairs; TRUMANS CRS uses the 89-pair subset.}
\label{tab:supp_generation_views}
\begin{tabular}{@{}llcccccccc@{}}
\toprule
& & \multicolumn{3}{c}{Video quality} & \multicolumn{3}{c}{State (\%)} & \multicolumn{2}{c}{CRS} \\
\cmidrule(lr){3-5}\cmidrule(lr){6-8}\cmidrule(l){9-10}
Dataset & Method & PSNR$\uparrow$ & SSIM$\uparrow$ & LPIPS$\downarrow$ &
Update acc.$\uparrow$ & AR$\uparrow$ &
Inc. moved$\downarrow$ & Correct$\uparrow$ & Stale$\downarrow$ \\
\midrule
TRUMANS & EgoSim fine-tuned & 18.16 & .736 & .223 & 51.5 & 46.4 & 9.0 & .274 & .107 \\
 & Single & 23.29 & .810 & .136 & 54.3 & 51.6 & 8.3 & .330 & .084 \\
 & Ours (independent views) & 23.38 & .811 & .134 & 54.3 & 50.7 & 8.8 & .288 & .158 \\
 & Ours & \textbf{23.78} & \textbf{.815} & \textbf{.129} & \textbf{61.5} & \textbf{55.8} & \textbf{8.0} & \textbf{.428} & \textbf{.042} \\
\midrule
ADT & EgoSim fine-tuned & 23.29 & .756 & .144 & 45.2 & 24.8 & 1.3 & -- & -- \\
 & Single & 26.00 & .794 & .104 & 50.3 & 29.8 & 1.3 & -- & -- \\
 & Ours (independent views) & 25.49 & .776 & .108 & \textbf{55.5} & \textbf{34.2} & 1.3 & -- & -- \\
 & Ours & \textbf{26.17} & \textbf{.796} & \textbf{.102} & 52.9 & 31.6 & \textbf{0.8} & -- & -- \\
\bottomrule
\end{tabular}
\end{table*}

\begin{table}[t]
\centering
\small
\setlength{\tabcolsep}{4pt}
\caption{\textbf{Delayed observation.} Re-observation LPIPS over 65 events
from 49 clips and CRS over 55 observations from 39 clips, as in Table~3.}
\label{tab:supp_delayed_views}
\begin{tabular}{@{}lccc@{}}
\toprule
& & \multicolumn{2}{c}{CRS} \\
\cmidrule(l){3-4}
Method & LPIPS$\downarrow$ & Correct$\uparrow$ & Stale$\downarrow$ \\
\midrule
EgoSim fine-tuned & .457 & .309 & .055 \\
Single & .391 & .273 & .055 \\
Ours (independent views) & .387 & .273 & \textbf{.036} \\
Ours & \textbf{.373} & \textbf{.400} & \textbf{.036} \\
\bottomrule
\end{tabular}
\end{table}

For delayed observation (Table~\ref{tab:supp_delayed_views}), each setting generates both chunks on the same
62 clips, updating the shared twin from its own first-chunk predictions.
Independent generation lowers correct observations from .400 to .273 and
raises re-observation LPIPS from .373 to .387; CRS classifies 19
observations as omitted under independent generation, versus 11 under
joint generation.

\paragraph{EgoSim comparison.}
We fully fine-tune EgoSim-14B~\cite{egosim} on the same 31,490 training
views as our Video Generator for 8,000 updates, with batch size 16 and
learning rate $10^{-5}$. It generates each view independently from
starting-state twin renders, hand videos, an initial RGB frame, and a
caption.
All methods use the same Geometry Interpreter, Pose Reader, and CRS.

Ours retains higher video fidelity and update accuracy than fine-tuned
EgoSim on both datasets (Table~\ref{tab:supp_generation_views}), including a 10.0-point
TRUMANS update-accuracy gain (95\% CI $[5.2,14.7]$).
On TRUMANS, most of the update-accuracy and CRS-correct gain over
fine-tuned EgoSim comes from joint generation.

\section{Data Preprocessing}
\label{sec:supp_preprocessing}

\begin{figure*}[t]
  \centering
  \includegraphics[width=\textwidth]{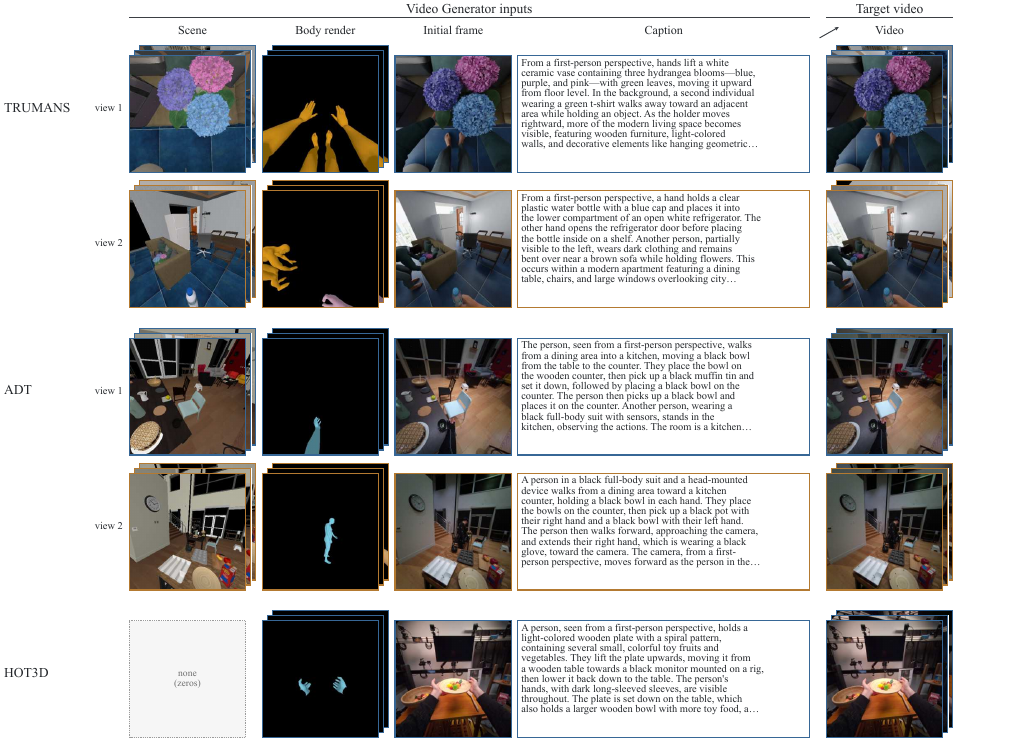}
  \caption{\textbf{Video Generator training data.} One training clip per source with the inputs (scene render, body render, initial frame, caption) and the target video; stacks show frames 0, 40 and 80 from front to back. HOT3D clips have one person and no scene condition.}
  \label{fig:supp_training_samples}
\end{figure*}

\begin{table*}[t]
\centering
\small
\setlength{\tabcolsep}{4pt}
\caption{\textbf{Training sources.}
The Video Generator (VG) is supervised on RGB only; the Geometry Interpreter (GI)
predicts ID, NOCS, and depth videos rendered from the object twin.
Scene conditions are starting-state twin renders.}
\label{tab:supp_training_sources}
\begin{tabular*}{\textwidth}{@{\extracolsep{\fill}}llcccrr@{}}
\toprule
Source & Content & Views & Object twin & Scene condition & VG & GI \\
\midrule
TRUMANS & Two actors, each action visible & 2 & \checkmark & \checkmark & 6,767 & 5,582 \\
 & Two actors, a moved object seen in both views & 2 & \checkmark & \checkmark & 1,800 & 1,602 \\
 & One actor, actor and observer cameras & 2 & \checkmark & \checkmark & 2,017 & 2,051 \\
 & One actor & 1 & \checkmark & \checkmark & 2,863 & 2,676 \\
\midrule
ADT & Concurrent recordings of two people & 2 & \checkmark & \checkmark & 540 & 469 \\
 & One person & 1 & \checkmark & \checkmark & 1,006 & 1,006 \\
 & Two people, one camera & 1 & \checkmark & \checkmark & 1,683 & -- \\
 & One camera, no body capture & 1 & \checkmark & \checkmark & 2,955 & -- \\
\midrule
HOT3D & Hand--object interaction & 1 & objects only & -- & 735 & -- \\
\midrule
Total & & & & & 20,366 & 13,386 \\
\bottomrule
\end{tabular*}
\end{table*}

\paragraph{Training sources.}
Table~\ref{tab:supp_training_sources} lists the training sources, with examples
in Fig.~\ref{fig:supp_training_samples}. The
paired data are two-person TRUMANS animations built from different time
segments of one-person sequences and concurrent ADT recordings with
digital twins. One-view TRUMANS and ADT clips and HOT3D~\citep{hot3d} add human--scene
and hand--object interactions. HOT3D provides object twins without scene
geometry, so its examples have no scene condition.
Body conditions are the actors' character meshes for TRUMANS, SMPL-X fitted
to OptiTrack skeletons with image-based finger estimates for the paired and
one-person ADT clips, the camera wearer's hands estimated from RGB for the
other ADT clips (with the other person's body when it is captured), and both
MANO hands for HOT3D.

\paragraph{TRUMANS synthesis.}
We replay two motion segments from the same session on a shared timeline,
filtering pairs by separation between body joints and conflicts in object
motion. Body conditions use the original character meshes.

\paragraph{ADT pairs.}
We align concurrent Aria recordings by capture time within the annotated
intervals, selecting clips with shared visible object instances.
Camera and object trajectories use ADT's shared scene frame.
After fitting SMPL-X to OptiTrack skeletons, we set fingers to accepted
image-based estimates or a mean hand pose.

\paragraph{Twin and camera preparation.}
We separate person-free static geometry from movable object meshes,
storing each object's local geometry and world pose.
Twin and body conditions use the selected ego cameras and frame times.
For ADT, body renders retain the paired RGB intrinsics and capture-time
camera poses.

\subsection{Twins for Real Captures}
\label{sec:supp_captured_twins}
\begin{figure*}[t]
  \centering
  \includegraphics[width=\textwidth]{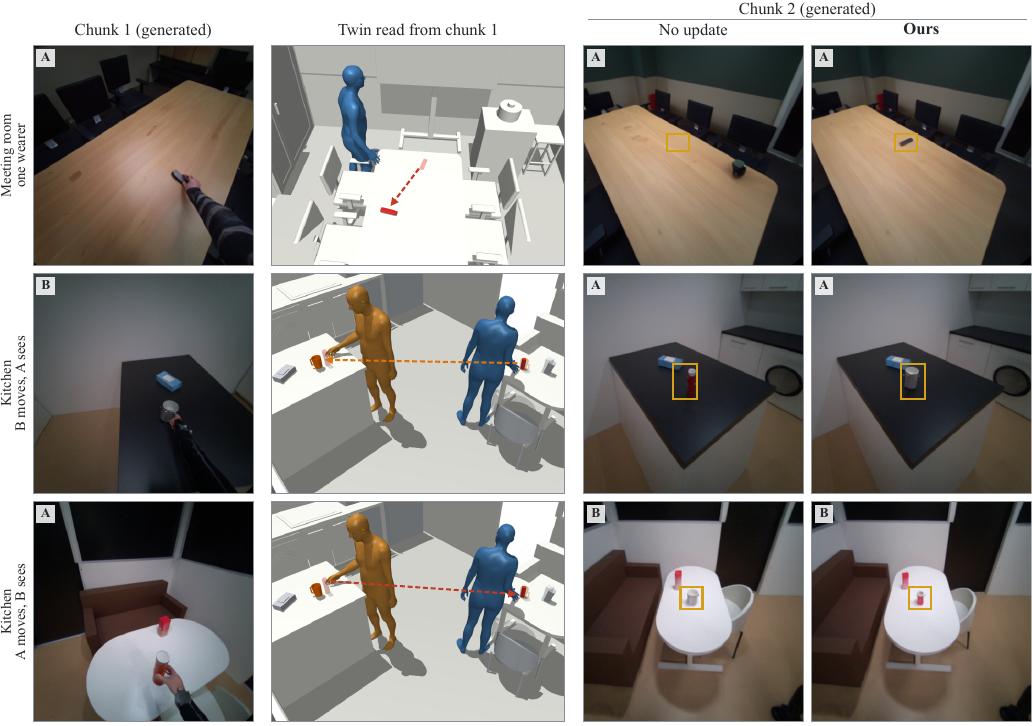}
  \caption{\textbf{Real captures.} The twin is read from the generated
  chunk 1 (arrows: read changes), and chunk 2 is generated with and without
  this update; letters give the view and boxes mark the same image region.
  Top: the wearer moves a remote and later looks back at the table. Middle and
  bottom: in the kitchen, B moves the jug onto the island while A takes the tube to
  the table; each later sees the other's change.}
  \label{fig:real_capture}
\end{figure*}
Fig.~\ref{fig:real_capture} shows two captured rooms: re-observation by the
same wearer in a meeting room, and in a kitchen, changes made by each wearer
and seen by the other. Chunk 2 continues from chunk 1's last generated frame with and without
the update.

For the kitchen, a coding agent marks furniture corners in rectified Aria
RGB and fits furniture fronts by least squares with front-plane priors
from Project Aria's Machine Perception Services (MPS)~\cite{projectaria}.
A procedural builder assembles the fitted geometry and separate hinged
parts. For the meeting room, the agent writes a room layout from Aria RGB and
MPS semidense points, then assembles it with AHa-3D
RoomKit~\cite{xu2026aha3d} and custom parts.

\section{Three-Chunk Example}
\label{sec:supp_three_chunk}

\begin{figure*}[t]
  \centering
  \includegraphics[width=\textwidth]{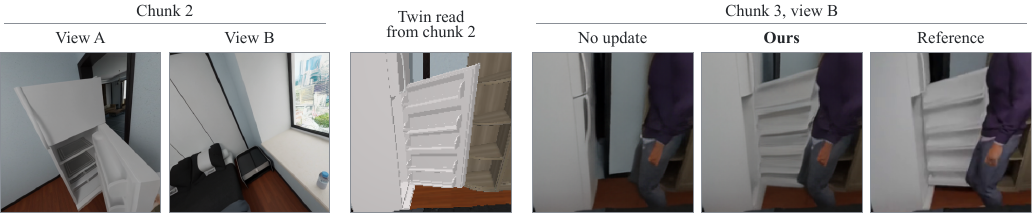}
  \caption{\textbf{Delayed observation across three chunks.} A opens the
  refrigerator door in chunk 2 while B looks elsewhere. The twin read from
  chunk 2, rendered from B's chunk-3 camera, keeps the door open; in B's chunk-3
  view, Ours shows the open door and No update draws it closed.}
  \label{fig:supp_three_chunk_fridge}
\end{figure*}

Fig.~\ref{fig:supp_three_chunk_fridge} extends a delayed-observation clip to
three chunks (frames 0--240). Ours reads the generated video at frames 80
and 160 and updates the twin both times, with no ground-truth object state
after the start; No update keeps the initial twin.

\section{Delayed Observation Details}
\label{sec:supp_generation_seeds}

\begin{table}[t]
\centering
\small
\setlength{\tabcolsep}{3.5pt}
\caption{\textbf{Second generation seed.} Only chunk 2 is regenerated;
CRS uses the 55 observations and LPIPS the 65 events of Table~3.}
\label{tab:supp_generation_seeds}
\begin{tabular}{@{}llccc@{}}
\toprule
Seed & Method & Correct$\uparrow$ & Stale$\downarrow$ & LPIPS$\downarrow$ \\
\midrule
42 & No update & .182 & .291 & .409 \\
 & MuJoCo state & .291 & .127 & .401 \\
 & Ours & \textbf{.400} & \textbf{.036} & \textbf{.373} \\
\midrule
43 & No update & .145 & .200 & .403 \\
 & MuJoCo state & .291 & .127 & .391 \\
 & Ours & \textbf{.382} & \textbf{.036} & \textbf{.369} \\
\bottomrule
\end{tabular}
\end{table}

Table~\ref{tab:supp_generation_seeds} regenerates chunk 2 of the delayed-observation
clips with a second seed, keeping everything else fixed; the ordering of the
three methods in correct, stale, and LPIPS is the same for both seeds.
For Ours minus No update, Rule state, and MuJoCo state in Table~3, paired
95\% clip bootstrap intervals (5,000 resamples for CRS and 2,000 for LPIPS)
are $+.218$ $[+.104,+.340]$, $+.182$ $[+.059,+.309]$, and $+.109$
$[.000,+.226]$ for correct; $-.255$ $[-.396,-.130]$, $-.145$
$[-.286,-.032]$, and $-.091$ $[-.213,.000]$ for stale; and $-.036$
$[-.058,-.014]$, $-.032$ $[-.054,-.012]$, and $-.028$ $[-.048,-.008]$
for LPIPS.

\paragraph{Delayed-observation population.}
We construct 62 clips from held-out TRUMANS motion sessions in seven
rooms. We replay two motion segments from the same session together,
sampling every second source frame to obtain 161 frames. The two chunks
use frames 0--80 and 80--160 of this continuous replay, including the
same body and camera trajectories at their shared boundary.
Candidates with conflicting object manipulations or colliding bodies
are rejected. We select object changes exceeding 10\% of the object's
diameter by frame 80, with the target covering fewer than 200 pixels
in a participant's view at that boundary and at least 200 pixels later.
Visibility is measured in $480\times480$ object-ID renders with scene
occlusion but without people. A cross-person event additionally requires
the observer to remain below this visibility threshold from the first
significant displacement through frame 80 while the other participant
sees the object. Repeated candidates for the same source object motion
are reduced to one window and observer, preferring cross-person events
and longer later visibility.

From these 62 clips, LPIPS scores reference-object regions over
65 cross-person events from 49 clips; CRS uses 55 eligible
observations from 39 clips. LPIPS uses chunk-2 frames in which the target's
reference ID mask covers at least 200 pixels. We expand its bounding box
by 10\% on each side, resize the generated and reference crops to
$128\times128$, and average AlexNet LPIPS over frames, then events.
Undecided fractions are .255 for No update, .309 for Single long video, .273 for Rule state, .291 for MuJoCo state, .309 for Ours without
NOCS maps, .273 for Ours, and .327 for GT twin. The correct fraction on
reference video is .964 (53/55).

\section{Human Audit of CRS}
\label{sec:supp_human_audit}
\begin{table}[t]
\centering
\footnotesize
\setlength{\tabcolsep}{2.5pt}
\caption{\textbf{Human labels and CRS on the same observations.}
Correct and stale counts per method (percentages of 55 observations).}
\label{tab:supp_human_audit}
\begin{tabular}{@{}lcccc@{}}
\toprule
 & \multicolumn{2}{c}{Human} & \multicolumn{2}{c}{CRS} \\
\cmidrule(lr){2-3}\cmidrule(l){4-5}
Method & Correct$\uparrow$ & Stale$\downarrow$ & Correct$\uparrow$ & Stale$\downarrow$ \\
\midrule
Ours & \textbf{33 (60.0\%)} & \textbf{2 (3.6\%)} & \textbf{22 (40.0\%)} & \textbf{2 (3.6\%)} \\
MuJoCo state & 25 (45.5\%) & 8 (14.5\%) & 16 (29.1\%) & 7 (12.7\%) \\
No update & 20 (36.4\%) & 15 (27.3\%) & 10 (18.2\%) & 16 (29.1\%) \\
\bottomrule
\end{tabular}
\end{table}

\begin{table}[t]
\centering
\footnotesize
\setlength{\tabcolsep}{1.6pt}
\caption{\textbf{Human and CRS label pairs.} Counts over the 165 items of the
three methods. Among the 102 items decided by both, four-way agreement is
54.9\% ($\kappa=0.34$).}
\label{tab:supp_human_pairs}
\begin{tabular}{@{}lcccccc@{}}
\toprule
 & \multicolumn{6}{c}{CRS label} \\
\cmidrule(l){2-7}
Human label & Correct & Stale & Omitted & Duplicated & Undecided & One-region \\
\midrule
Correct & 27 & 7 & 13 & 2 & 26 & 3 \\
Stale & 3 & 14 & 1 & 5 & 2 & 0 \\
Omitted & 8 & 2 & 15 & 4 & 9 & 0 \\
Duplicated & 0 & 1 & 0 & 0 & 0 & 0 \\
Undecided & 10 & 1 & 3 & 1 & 8 & 0 \\
\bottomrule
\end{tabular}
\end{table}

\paragraph{Procedure.}
One author labels 165 items from Table~3, 55 observations per method,
in shuffled order with method identities hidden. On 30 blind repeats,
five-way self-agreement is 76.7\% (Cohen's $\kappa=0.65$). The criterion
is whether the object is visibly drawn in its new state; blur alone is
not an error. The annotator views $256\times256$ crops of the
$480\times480$ generations.

\paragraph{Results.}
The human labels preserve the CRS ordering: Ours, MuJoCo state, then
No update for correct, and the reverse for stale
(Table~\ref{tab:supp_human_audit}).
The human correct difference between Ours and MuJoCo state is
$+14.5$ percentage points ($[3.8,26.5]$, resampling 39 clips).
CRS compares reference-region appearance, whereas the
human audit judges visible object configuration.
Items that the human labels correct but CRS does not are similar in number
across methods (18 for Ours, 17 for MuJoCo state, and 16 for No update),
so this disagreement does not favor one method.
Restricting the visible new-state area to at least 250, 500, or
1,000 pixels preserves the ordering for both human and CRS correct
fractions.

\section{Joint RGB and Geometry Map Generation}
\label{sec:supp_joint_generation}

\begin{figure*}[t]
  \centering
  \includegraphics[width=\textwidth]{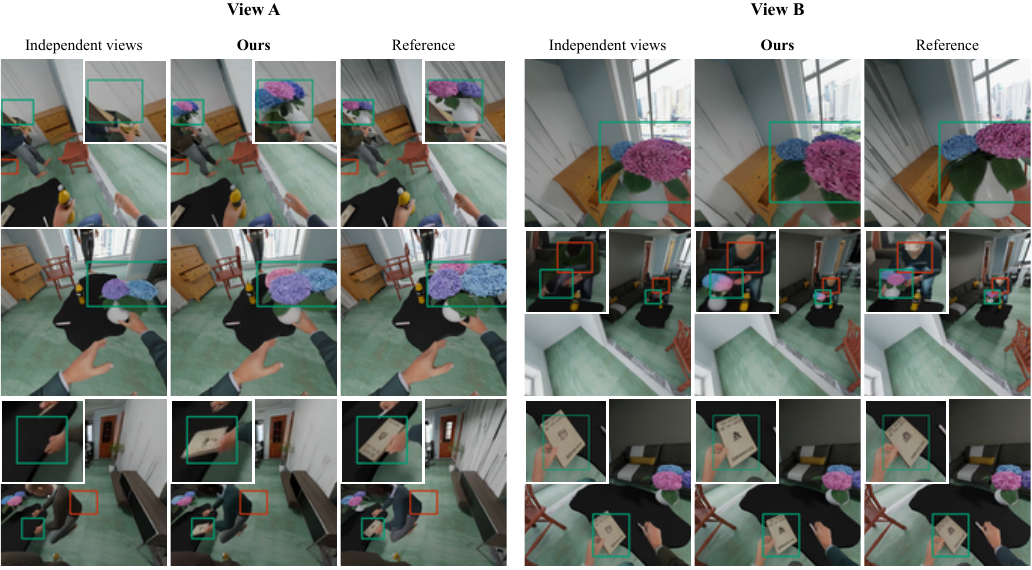}
  \caption{\textbf{Generating both views jointly versus independently.} Each row
  shows both participants' views at the same frame, with boxes and insets as in
  Fig.~\ref{fig:supp_qual_trumans}. Generated independently, the actor's view shows
  the object in hand while the observer's view loses it (actor B in rows 1 and
  3, actor A in row 2); generated jointly, both views agree with the reference.}
  \label{fig:supp_joint_separate}
\end{figure*}

The joint model uses rendered inputs as channel conditions and is trained
for 8,000 updates; a matched-conditioning control uses the same
conditioning, training mixture, and updates but generates RGB only, and
our interpreter predicts its geometry maps.
Table~\ref{tab:supp_joint_generation} compares them on the same 170
TRUMANS and 78 ADT pairs with the same Pose Reader. Per two-view chunk on
one H100, our generator and interpreter take 69.7\,s and joint generation
129.1\,s.
Generating the maps with the RGB does not raise update accuracy over our
separate interpreter, lowers AR on both datasets, and takes 1.85 times as
long per chunk.

\begin{table}[t]
\centering
\footnotesize
\setlength{\tabcolsep}{4pt}
\caption{\textbf{Joint versus separate generation.}
State entries are joint minus each comparator in percentage points, with
paired 95\% bootstrap intervals.}
\label{tab:supp_joint_generation}
\begin{tabular}{@{}lcc@{}}
\toprule
Metric & TRUMANS & ADT \\
\midrule
\multicolumn{3}{@{}l}{\emph{Joint minus our generator and interpreter}} \\
Update accuracy & $-1.0\;[-5.6,+3.5]$ & $-3.9\;[-10.4,+2.5]$ \\
AR & $-4.5\;[-7.8,-1.4]$ & $-10.5\;[-15.4,-5.9]$ \\
\midrule
\multicolumn{3}{@{}l}{\emph{Joint minus matched-conditioning control}} \\
Update accuracy & $+0.0\;[-4.7,+5.0]$ & $+7.1\;[+1.1,+13.6]$ \\
\bottomrule
\end{tabular}
\end{table}

\section{Additional Qualitative Results}
\label{sec:supp_qualitative}
\begin{figure*}[p]
  \centering
  \includegraphics[width=\textwidth]{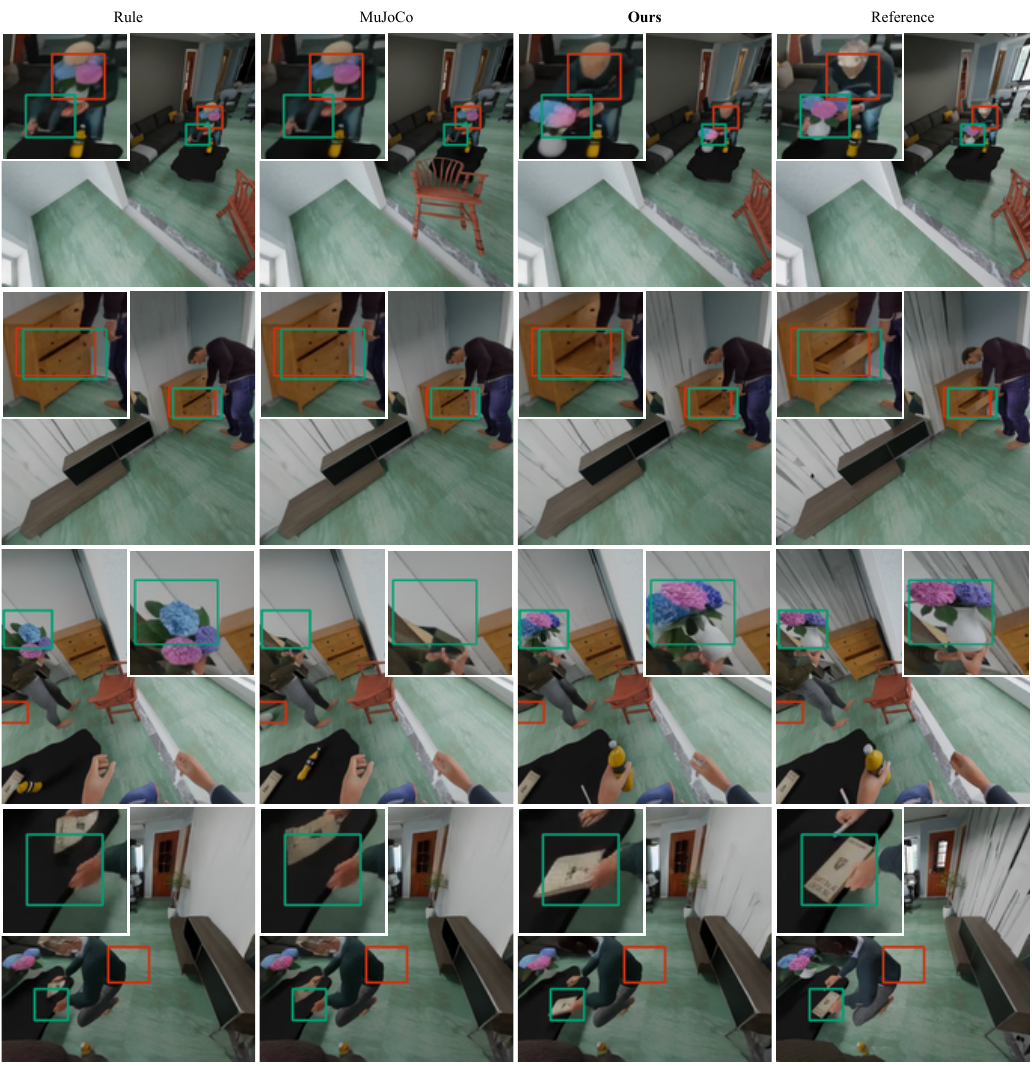}
  \caption{\textbf{Additional TRUMANS comparisons with the engine baselines.}
  Each row shows an observer view of a held-out pair at one frame. Green and
  red boxes mark the object's current and starting poses, and insets enlarge
  the same region in every column.}
  \label{fig:supp_qual_trumans}
\end{figure*}

\begin{figure*}[p]
  \centering
  \includegraphics[width=\textwidth]{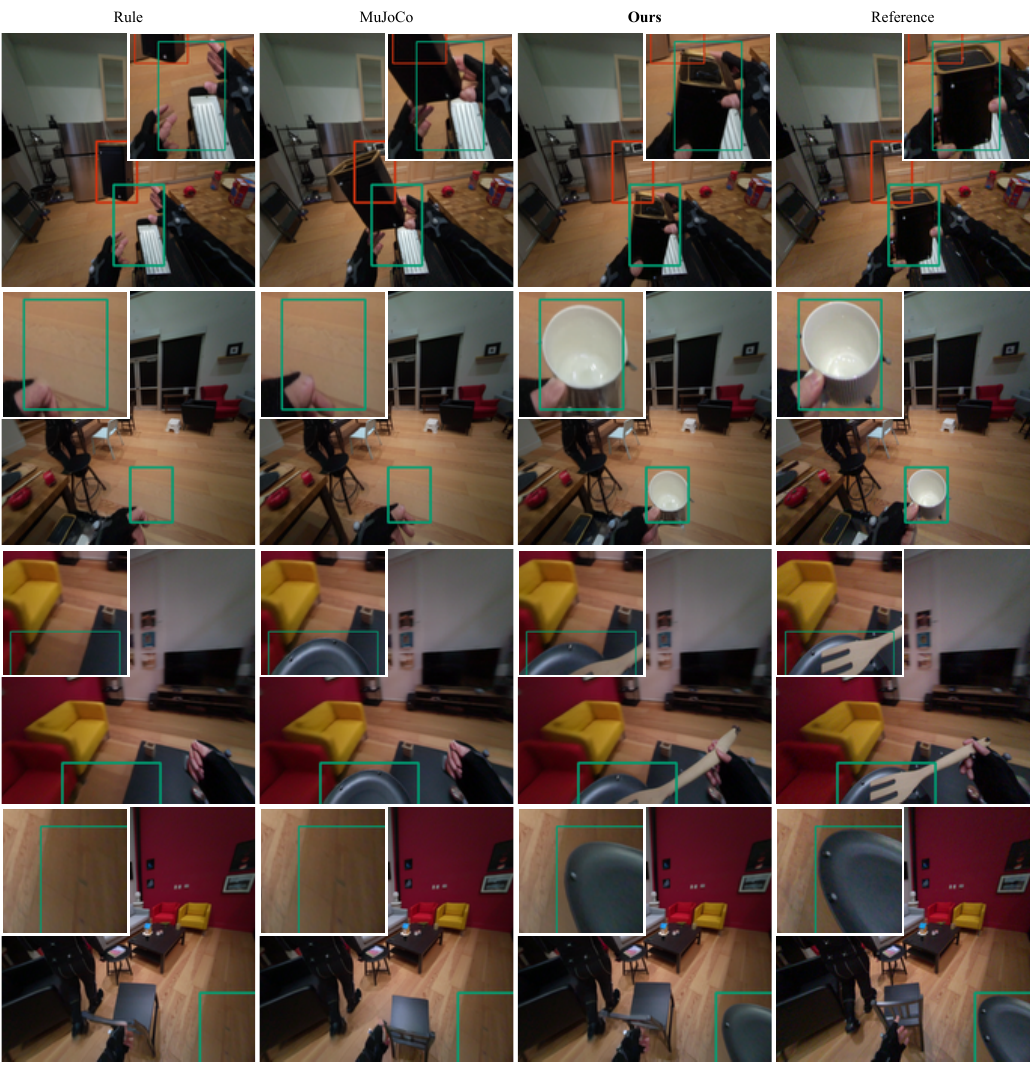}
  \caption{\textbf{Additional ADT comparisons with the engine baselines.}
  Each row shows one participant's view of a held-out real recording, with
  boxes and insets as in Fig.~\ref{fig:supp_qual_trumans}. In the third row,
  only Rule loses the dish, because its grip test never fires on it.}
  \label{fig:supp_qual_adt}
\end{figure*}

Fig.~\ref{fig:supp_joint_separate} compares generating both views jointly
with generating each view independently.
Figs.~\ref{fig:supp_qual_trumans} and~\ref{fig:supp_qual_adt} compare more
single-chunk interactions with the engine baselines on TRUMANS and ADT.

\end{document}